\documentclass[runningheads]{llncs}
\usepackage[T1]{fontenc}
\usepackage{graphicx}
\usepackage{cite}
\usepackage{multirow}
\usepackage{amsmath}
\usepackage[pagebackref=false,breaklinks=true,letterpaper=true,colorlinks,bookmarks=false]{hyperref}
\begin{document}
\title{Revisiting Point Cloud Representations Across Heterogeneous Sensors
}
\titlerunning{Revisiting Point Cloud Representations}
%
\author{
Laurenz Reichardt 
\and
Mario Speckert 
\and
Alexander Musiat 
\and
Oliver Wasenm\"uller 
}
\authorrunning{L. Reichardt et al.}
%
\institute{Mannheim University of Applied Sciences, Germany \\
\email{\{l.reichardt, m.speckert, a.musiat, o.wasenmueller\}@th-mannheim.de}
}

\maketitle              
\begin{abstract}
This work empirically investigates point cloud data representations and fundamental learned operators for deep learning based 3D object detection across four sensor types: stereo cameras, Time-of-Flight (ToF), LiDAR, and 3+1D radar.
The objective is to determine which design choices perform best for each sensor modality and to provide actionable guidance for neural network architectural decisions that address the cross-sensor domain gap in point cloud perception.
To achieve this, we construct a unified experimental meta architecture that standardizes model design, training settings, and model capacity.
Experiments are performed on thirteen operator variants using indoor and outdoor point cloud data.
The results show that the optimal representation and operator depend strongly on point cloud density and distribution.
Sparse convolution on uniform cubic voxels performs best in dense indoor environments, whereas kNN based operators on unstructured point clouds achieve the strongest results in sparse outdoor settings.
These findings provide the first controlled cross-sensor comparison of core point cloud representations and offer practical guidance for designing models that generalize across heterogeneous sensing modalities.
\end{abstract}
\section{Introduction}
Point cloud data underpins diverse technologies such as autonomous systems, industrial processes and spatial mapping, providing three-dimensional information critical for perception, analysis, and decision-making.
Point clouds are captured by sensors of differing principles, ranges, resolutions, precisions, and failure modes, with Time-of-Flight (ToF) and stereo cameras commonly used indoors and LiDAR and 3+1D radar outdoors.
Consequently, data is heterogeneous, representing scenes as unordered, sparse sets of points with substantial variability in density and distribution.
Neural networks typically do not operate directly on unordered point clouds but rely on intermediate data representations that impose spatial structure.
These can be classified into three categories.
Point-based methods primarily leverage grouping or graph-based algorithms to build local relationships within a point cloud.
Volumetric approaches discretize the point cloud into 3D grids, while projection-based methods map data onto 2D planes, such as range images or bird’s-eye views.
Hybrid neural networks combine representations to exploit complementary strengths.

However, current research in point cloud perception is highly fragmented, with neural network architectures tailored to specific sensor types or data representations, differing significantly in model scale, layer design, and training strategies, complicating direct comparison.
Coupled with the heterogeneity of point cloud data, this creates a sensor domain gap in which models fail to generalize across sensors or tasks.
Early efforts in multi-sensor point cloud learning exist but lack a controlled evaluation that isolates the effect of data representations and operators across fundamentally different sensor types.

We address this open question through a systematic comparison of point cloud representations and thirteen fundamental learned operators.
Our study employs an experimental meta architecture that enforces a unified network design and standardized training conditions.
Experiments on object detection using real-world data from stereo, ToF, LiDAR, and 3+1D radar sensors enable cross-sensor insights.
This study aims to guide future research in generalizable models toward bridging the sensor domain gap.

\section{Related Work}

\subsection{Methods for 3D Object Detection}

We review point cloud architectures organized by data representation and their application to 3D object detection in indoor and outdoor environments.

\textbf{Point based methods} operate on spatially unstructured point clouds and avoid discretization loss, but the absence of consistent point ordering presents a core challenge.
PointNet \cite{PointNet} learns order-invariant features using pointwise MLPs and symmetric pooling, while PointNet++ \cite{pointnet++} captures local geometry by applying PointNet layers to neighborhoods formed via fixed radius or kNN.
This approach of pointwise feature extraction, neighborhood grouping, and order-invariant aggregation underpins many later methods \cite{assanet,pointmeta,pointvector}.
Edge Convolution \cite{dgcnnh} enables adaptive neighborhoods by forming kNN graphs based relative feature distances rather than spatial coordinates.
Self-attention \cite{attention} naturally complements this paradigm, enabling permutation-invariant transformers without fixed point ordering \cite{pointtransformerv1,pct,pointformer}.
KPConv \cite{kpconv} instead performs convolution by associating points with the nearest weights of a spherical kernel.
PointNet++ in its fixed radius variant has become foundational for point based 3D detection for both indoor \cite{votenet,3detr,groupfree3d} and outdoor \cite{pointrcnn,3dssd,iassd} settings.
However, feature propagation is restricted to valid points, which is particularly limiting in sparse outdoor data, motivating adaptive neighborhoods \cite{DBQ} and point dilation \cite{PDM}.
Despite their flexibility, point-based methods often struggle with extreme sparsity or long-range structure, limiting cross-sensor robustness.

\textbf{Voxel based methods} discretize point clouds into volumetric partitions arranged on 3D grids, which introduces quantization errors.
Cartesian grids are typical, though cylindrical \cite{cylinder3d,helixnet} and spherical \cite{sphereformer,btc} partitions have been proposed to align with LiDAR scans patterns.
Early voxel-based detectors \cite{voxelnet} use dense 3D convolution, which scales cubically with resolution and wastes computation on empty space.
Sparse 3D convolution \cite{SparseConvNet} processes only occupied voxels, with SECOND \cite{second-spconv} introducing it for 3D detection, forming the foundation for subsequent voxel-level methods \cite{voxelrcnn,voxelnext,fcaf,cagroup} and sparse attention-based detectors \cite{sphereformer,votr,swin3d}.
Recent methods process voxels in fixed-length sequences instead of sparse spatial neighborhoods, enabling efficient dense attention \cite{octformer,pointTransformerv3,ptx}.
Sparse convolution and attention both have also been extended to octrees \cite{ocnn,octr}.
Sparse convolution remains central, with even transformer-based detectors relying on convolutional backbones for tokenization or interleaving convolution throughout network layers.

\textbf{Projection based methods} either use sensor native formats, such as Time-of-Flight and stereo sensor depth images and LiDAR range images, or map point cloud data to discrete 2D grids such as bird’s-eye view (BEV) \cite{complexyolo}.
Although range images were adopted early for detection \cite{v3drangeimage}, they underperform compared to BEV projections.
Recent research suggests this is likely due to 2D convolutional kernels misaligning with the underlying 3D structure \cite{rangedet,rangettp,rangeperception}.
PointPillars \cite{pointpillars} encodes points via an MLP before BEV projection, improving performance and inspiring subsequent extensions \cite{pillarnet,pillarnest,polarnet}.
Both sparse and fixed sequence attention mechanisms have been applied in BEV space \cite{swformer,singlestridetransformer,flatformer}, including adaptations for detection in 3+1D radar \cite{srff,radarpillars}.
Projection approaches provide efficiency but introduce irreversible information loss, and their suitability varies significantly across sensor types and tasks.

\textbf{Hybrid methods} combine multiple representations to leverage complementary strengths.
Sparse point-voxel convolution couples voxel and point branches \cite{spvcnn-torchsparse}, while point wise convolution \cite{dvnet} dynamically voxelizes local neighborhoods around each point.
Tri plane projection has been applied to LiDAR semantic segmentation \cite{waffleiron,wafflerange} and has been extended to detection for 3+1D radar \cite{smiformer} and on indoor stereo and ToF data \cite{condaformer}.
Other detectors extract coarse features in one representation and refine in another \cite{pvrcnn,sassd,pgrcnn,mvfan,uni2det}.
Some transformer based detectors leverage the flexibility of attention, fusing representations through interactions among keys, queries, and values \cite{seed,uni3detr}.
While hybrid methods can improve performance, their architectural complexity complicates systematic comparison to other methods.

\subsection{Cross-Sensor and Multi-Domain Learning}
Recent studies are addressing the challenge of training with multiple point cloud datasets.
One line of research seeks to achieve this learning without modifying the underlying network architecture \cite{swin3d,unidet3d}.
In parallel, other investigations are developing specialized normalization layers.
These components are designed to reduce the issue of negative transfer when a model is trained on data from several different domains \cite{pointTransformerv3,uni2det,oneforall}.
OneDet3D \cite{oneforall} is notable in training on both indoor and outdoor data.
However, a key gap remains wherein these methods adopt a fixed network architecture, but do not fundamentally examine how the choice of data representation and core operator affects performance across sensors.

\section{Method}\label{method:main-section}
\begin{figure}[t!]
  \centering
  \includegraphics[width=1.0\columnwidth]{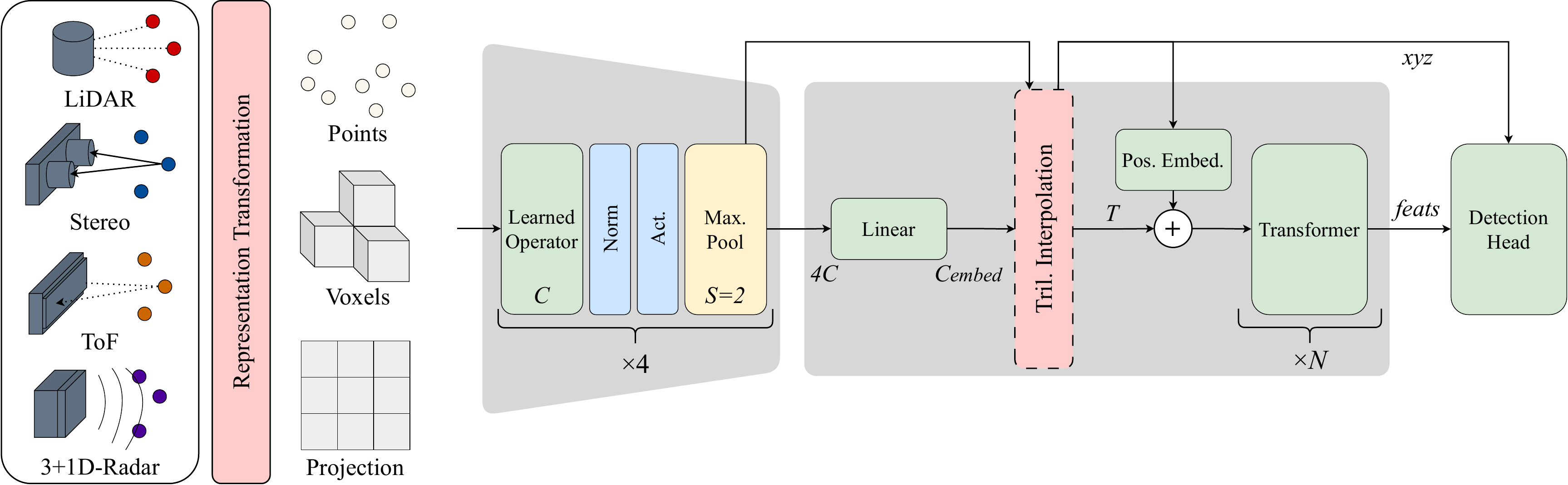}
  \caption{
    The experimental meta-architecture processes point cloud representations agnostically through four-stage hierarchical tokenization, transformer encoding, and a point-based head, yielding a consistent detector across all experiments.
    Model capacity is controlled by the channel size $C$ to ensure fair comparison.
    Thirteen core operators covering point, voxel, projection, and hybrid methods are evaluated.
  }
  \label{fig:meta-architecture}
\vspace*{-\baselineskip}
\end{figure}

This motivates our controlled study.
We construct a unified experimental meta architecture to directly compare the effects of different point cloud representations and operators.
By isolating these factors, our framework enables a controlled and comparable analysis across sensors.
The architecture, illustrated in Figure \ref{fig:meta-architecture}, is inspired by the modality agnostic operation of transformers on generic token embeddings rather than sensor- or representation specific structures.
Input data is first transformed into a chosen point cloud representation, then tokenized using a hierarchical encoder composed of representation-specific operators.
The resulting tokens are processed by transformer layers and finally passed to a point based detection head.
This design ensures a consistent detector across experiments, with architectural variation limited to the tokenization stage.

\subsection{Point Cloud Representation}\label{method:representations}

Point-based methods operate directly on raw point data and require no preprocessing. 
After each stage, farthest point sampling (FPS) is used to hierarchically downsample the data, yielding a fixed number of tokens $T$.

For voxel-based methods, the number of output tokens cannot be set due to varying sparsity in the active grid.
Instead, the average token count $\overline{T}$ over a dataset depends on voxel sizes $v$, with larger voxels producing fewer tokens through coarser discretization.
Cartesian voxel grids use cubic partitions, reducing voxel sizes $\Delta x, \Delta y, \Delta z$ to a single parameter.
Spherical and cylindrical voxels expand with distance $r$ from the sensor, resulting in separate parameters $\Delta r, \Delta \theta, \Delta \phi$ and $\Delta r, \Delta \theta, \Delta z$, respectively.
The optimal choice of $v$ depends on point density and sensor range and lies in a continous search space.
Each dataset sample is voxelized, and differential evolution \cite{diffevo} is applied within bounds $v_{min}$ and $v_{max}$ to calibrate $v$ and minimize the error between $\overline{T}$ and the target token count $T$.
For octree representations, the tree depth is chosen to approximate $T$ while remaining restricted to values of $8^n$ imposed by the octant structure.

For projection-based experiments, BEV grid sizes are determined using the same evolutionary procedure. Setting $z=\infty$ reduces the search space to $\Delta x, \Delta y$ for Cartesian BEV and $\Delta r, \Delta \theta$ for polar BEV.
LiDAR and 3+1D radar experiments include range image projections, and Time-of-Flight and stereo data rely on sensor-native depth images, where $T$ is controlled by image height and width.
Following established practice in LiDAR range images \cite{rangedet}, when multiple points map to the same pixel, the closest point is retained.
This systematic calibration ensures comparable token counts across heterogeneous sensors.

\subsection{Tokenization and Transformer}\label{method:tokenizationandtransformer}
After converting the point cloud to the target representation, data is processed by a four-stage encoder that generates a sequence of tokens.
We apply a representation specific operator in each stage followed by normalization and activation, doubling the base channel size $C$.
Then spatial resolution is reduced by a factor of $S=2$ using max pooling.
This avoids learned downsampling for fair comparison, as it is not supported by all operators.

Point-based operators include fixed-radius and geometric kNN PointNet++ \cite{pointnet++}, spherical KPConv \cite{kpconv}, and feature-space kNN Edge Convolution \cite{dgcnnh}.
Voxel-based methods use sparse 3D convolution from SECOND \cite{second-spconv} on Cartesian, cylindrical and spherical grids, as well as octree convolution \cite{ocnn}.
Projection-based methods employ 2D convolutions, with Cartesian and polar BEV experiments following PointPillars \cite{pointpillars} by encoding points via an MLP before projection.
Hybrid architectures utilize sparse point-voxel convolution \cite{spvcnn-torchsparse} and parallel tri-plane convolution \cite{waffleiron}.
Many operator limit the number of points in the first layer (e.g., initial voxels \cite{second-spconv} or BEV pillars \cite{pointpillars}) or across all layers, such as $k$ in kNN \cite{pointnet++,dgcnnh} or sample size $n$ in radius  \cite{kpconv,pointnet++}.
When applicable, $k$ and $n$ are fixed across experiments to ensure fair comparison.
Coordinates, such as voxel grid centers, are propagated during tokenization, allowing each token to preserve a 3D position.

Output tokens $T_{out}$ are mapped to the embedding dimension $C_{embed}$ via a linear projection.
If $T_{out} > T$, tokens are subsampled via FPS.
If $T_{out} < T$, additional points are sampled via FPS and features are trilinearly interpolated.
Preliminary experiments show maintaining a constant token count preserves consistent learning capacity for transformer layers slightly improving performance, ensuring fair comparison. 
A pre-norm transformer with $N$ layers is applied, using a two-layer MLP to add a learned absolute positional embedding to each token.
This design yields a standardized architecture, with variation confined to the single variable $C$ that defines the channel size of the representation specific operator during tokenization.

\subsection{Point Head}
As all tokens are associated with a coordinate, the choice of point-based detection heads ensures compatibility across all representation and enables fair comparison.
For indoor benchmarks we adopt the query heads of GroupFree3D \cite{groupfree3d}, predicting semantic class, objectness score, and bounding box parameters.
We pass the tokens as candidates, allowing each token to function as a detection query.
For outdoor tasks we use a point based head adapted from PointRCNN \cite{pointrcnn}. Features produced by the transformer encoder are directly fed to the head for foreground segmentation and bounding box regression.
This eliminates the need for BEV projection commonly employed in outdoor detection pipelines \cite{second-spconv,votr,octr,pointTransformerv3,pgrcnn,uni2det}, which would alter the representation and compromise comparability.
This unified design ensures that performance differences are attributable to the representation and operator rather than downstream architectural variations.

\section{Experiments}\label{experiments:main-section}

We conduct object detection experiments on real world data across four sensor types, using SUN RGB-D \cite{sunrgbd} for Time-of-Flight and stereo data, KITTI \cite{kitti} for rotating LiDAR, and View-of-Delft (VoD) \cite{delft} for 3+1D radar.

\subsection{Experimental Design}
In our experiments we omit auxiliary information such as RGB in stereo, intensity of LiDAR, and velocity in radar and rely solely on spatial coordinates.
This choice is driven by the fact that spatial information is the only shared modality across sensors.
Although this omission reduces overall accuracy, keeping auxiliary information would introduce bias.
For example, the velocity of a single radar point directly reveals whether the point belongs to a moving object and indicates its object class without requiring any spatial context.
The same does not hold for determining object class from a single RGB value.
Such bias would disproportionately benefit methods in a single domain and compromise comparability across sensors.

In our experiments the point cloud representation resolution is varied as described in Section \ref{method:representations} to produce $\overline{T} \in {\{64, 128, 256, 512\}}$ tokens.
The 512 token configuration is omitted for 3+1D radar data since most point clouds contain fewer points.
The channel size $C$ is adjusted for each operator to maintain a comparable parameter count across experiments, while the embedding dimension is fixed at $C_{embed}=256$ with $N=6$ transformer layers.
Tokenization contains approximately 1M parameters for all operators.
The transformer layers and detection heads contain 11.6M parameters in indoor experiments based on GroupFree3D \cite{groupfree3d} and 10.1M parameters in outdoor experiments based on PointRCNN \cite{pointrcnn}.

All convolution layers use a kernel size of 3.
For sparse 3D convolution this results in a $3^3$ kernel covering up to 27 voxels.
Since sensor rays capture only the first surface, this grid is never fully occupied.
Assuming 50 percent sparsity, $n$ and $k$ are set to 15 for all applicable experiments.
The radius of fixed-radius operators is set to half the diagonal of the cubic $3^3$ kernel to ensure that all fixed-size operators share a comparable receptive field.
Detailed experiment configurations are provided in supplementary material \ref{sec:supp_imp_detail}.

\begin{table}[t!]
  \centering
  \includegraphics[width=1.0\columnwidth]{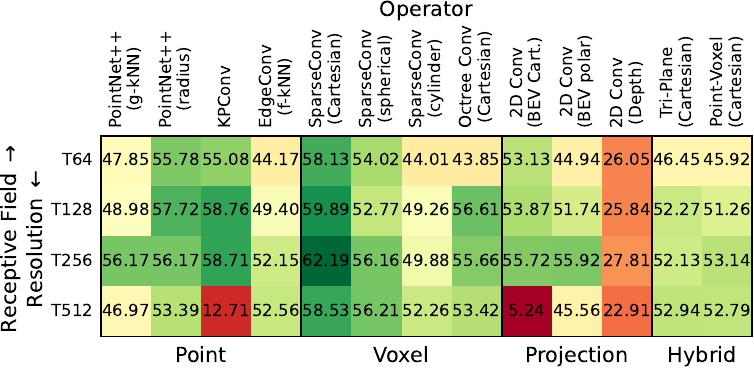}
  \caption{
  Object detection mAP on the Time-of-Flight subset of SUN RGB-D \cite{sunrgbd}.
  }
  \label{tab:tof-results}
\vspace*{-\baselineskip}
\end{table}

\subsection{Implementation, Datasets and Metrics}
Experiments on SUN RGB-D use the GroupFree3D training pipeline \cite{groupfree3d}, while KITTI and VoD experiments use OpenPCDet \cite{openpcdet}.
Point-based operators are implemented with OpenPoints \cite{pointnext} and easy-KPConv \cite{easykpconv}, and voxel-based methods use SpConv \cite{second-spconv} and O-CNN \cite{ocnn}.
All other operators are implemented in PyTorch \cite{pytorch}
As operators differ in support for training precision, all experiments are conducted in FP32 on a Nvidia H100.
Additional details are provided in supplementary material \ref{sec:supp_imp_detail}.

\textbf{SUN RGB-D.}
We evaluate on SUN RGB-D, which provides indoor RGB-D data with ground-aligned 3D boxes (z-axis rotation only). We follow standard practice and report mAP@0.25 across ten classes. The dataset is split into SUN RGB-D ToF (1.9k train/1.9k val) and SUN RGB-D Stereo (3.4k train/3.2k val). 

\textbf{KITTI.}
For outdoor LiDAR detection, we use KITTI with 3.7k train and 3.7k val samples, following the protocol in prior work. Evaluation uses AP@R11 with IoU thresholds of 0.7 (cars) and 0.5 (pedestrians/cyclists), and we report the mean over easy/moderate/hard categories. 

\textbf{View of Delft.}
We also evaluate on single-frame View of Delft, containing 3+1D radar point clouds (5.1k train/6.4k val). mAP is computed inside the driving corridor using IoU thresholds of 0.5 (cars) and 0.25 (pedestrians/bicyclists). 

\subsection{Results}

\textbf{Time-of-Flight} results are presented in Table \ref{tab:tof-results}, with Cartesian voxel based sparse 3D convolution achieving the best performance across all experiments.
Two patterns emerge.
First, uniform voxel partitions provide a clear advantage, as switching to non-uniform partitions based on spherical coordinates, cylindrical coordinates, or octrees reduces accuracy.
Second, increasing resolution reduces the effective receptive field, creating a tradeoff by reducing local context.
At the highest resolution of $T=512$, this reduction becomes detrimental.
Larger kernel sizes could mitigate this effect at the cost of additional parameters.
Here non-uniform voxel schemes are more robust, as their voxel sizes and receptive fields vary across the scene.
Most operators are affected by this tradeoff, with KPConv and bird’s eye view projections being the most sensitive and degrading severely due to limited spatial context.

Among point based methods, fixed radius operators perform best.
Indoor scenes exhibit high point density, which causes the receptive field of geometric kNN to shrink to the $k$ nearest points.
Fixed radius operators avoid this issue as the sampled points $n$ are not ordered by distance, effectively randomy sampling from the region.
In the case of KPConv its kernel weights are uniformly distributed, producing a grid like sampling pattern.

\begin{table}[t!]
  \centering
  \includegraphics[width=1.0\columnwidth]{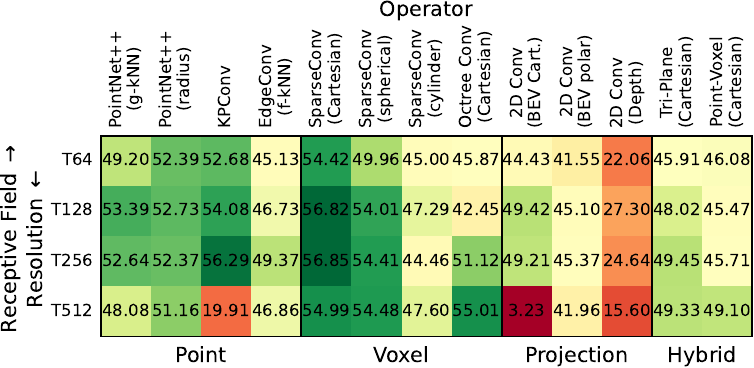}
  \caption{
    Object detection mAP on the stereo subset of SUN RGB-D \cite{sunrgbd}.
  }
  \label{tab:stereo-results}
\vspace*{-\baselineskip}
\end{table}

\textbf{Stereo} results for SUN RGB-D Stereo are reported in Table \ref{tab:stereo-results}.
Findings are consistent with those observed on ToF data, reflecting the similar environments and point densities.
Here too, the use of the sensor native depth image produces a substantial drop in detection accuracy, paralleling research in LiDAR range images, which indicates that classical 2D convolution is poorly suited for this representation \cite{rangedet,rangettp,rangeperception}.
Analysis of the loss components and predictions indicates that the primary source of performance degradation are errors in the heading estimation.
Combined with only adequate predictions of center, size, and class, the accumulated errors substantially reduce IoU, lowering precision at a 0.25 threshold. This effect is further amplified at an IoU threshold of 0.5.
In the $T=64$ configuration depth image precision is 0.046, seven times lower than the corresponding Cartesian voxel model at 0.325.

\textbf{LiDAR} results for KITTI are reported in Table \ref{tab:lidar-results}, contrasting sharply to those observed for ToF and stereo data.
Here kNN based operators outperform others by a wide margin, which can be attributed to the sparsity of LiDAR data increasing with distance from the sensor, resulting in some objects being represented by only a few points.
In this scenario, kNN effectively expands its receptive field in sparse regions, the opposite of its behavior in dense indoor point clouds.
Fixed-radius layers cannot achieve this effect, and when a radius contains only a single point, feature propagation is nonexistent.
If such points are subsequently removed by downsampling, the information is lost entirely, a limitation addressed in recent research \cite{DBQ,PDM}.
KPConv does not exhibit the same sensitivity and, unlike its behavior on indoor data, its spherical convolution kernel is robust to resolution changes.
For voxel-based methods, a spherical grid aligned with the LiDAR scan pattern slightly outperforms its counterparts.

\begin{table}[t!]
  \centering
  \includegraphics[width=1.0\columnwidth]{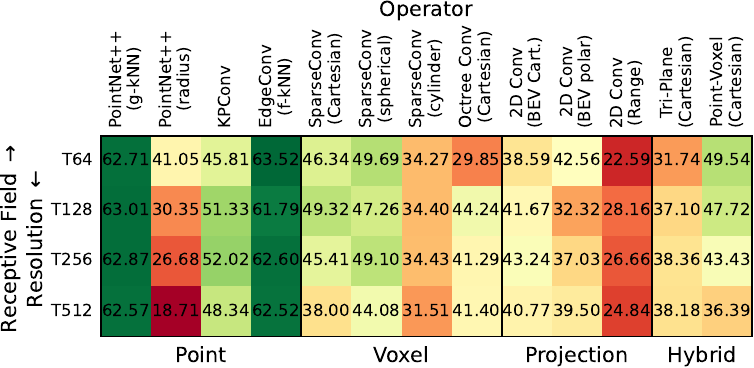}
  \caption{
    Object detection mAP@R11 on the LiDAR data of KITTI \cite{kitti}.
  }
  \label{tab:lidar-results}
\vspace*{-\baselineskip}
\end{table}

\textbf{3+1D Radar} results for View-of-Delft are presented in Table \ref{tab:radar-results}.
Overall trends are similar to those observed on LiDAR data, with kNN-based methods performing best due to their ability to adapt to extreme sparsity and noise. In contrast, fixed-radius point-based methods perform substantially worse.
PointNet++ repeatedly collapsed during training, which was mitigated by increasing the radius by a factor of three compared to KPConv to achieve comparable performance.
KPConv was unaffected, and the spherical kernel diameter was maintained equal to the cubic voxel diagonal.
These findings indicate that PointNet++ layers require larger neighborhood context in sparse point clouds and that the point-wise MLP symmetric aggregation is less robust to sparsity than convolution.
Additionally, as resolution increases and the effective receptive field decreases, many methods show reduced performance, with some low-resolution settings outperforming higher-resolution configurations.

\begin{table}[t!]
  \centering
  \includegraphics[width=1.0\columnwidth]{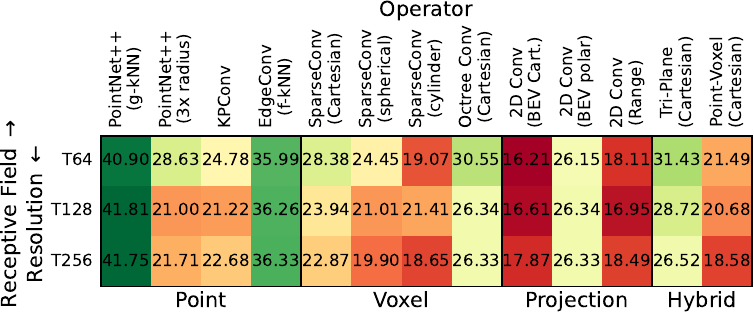}
  \caption{
    Object detection mAP on the 3+1D radar data of View-of-Delft \cite{delft}.
  }
  \label{tab:radar-results}
\vspace*{-\baselineskip}
\end{table}

\subsection{Analysis}
Analysis of experimental results across sensors reveals three key findings.

First, the optimal choice of data representation and learned operator depends on data density and sparsity.
As a reference, indoor SUN RGB-D ToF and stereo data exhibit average densities above $1000\,\text{points}/\text{m}^3$, whereas KITTI LiDAR has approximately $7\,\text{points}/\text{m}^3$ and View-of-Delft radar has fewer than $1\,\text{point}/\text{m}^3$.
These values vary with environment, sensor modality, and training settings.
In dense indoor environments, fixed-volume representations perform best, with sparse convolution on cubic voxels achieving the highest results.
In outdoor environments, point-based kNN methods excel because their kernels adapt to sparsity.
This can be explained by the fact that feature propagation in networks using point-wise or sparse operators is limited to valid points. In extremely sparse neighborhoods, some information may never reach local context or may be lost during downsampling. kNN propagation ensures information reaches neighboring points regardless of density.

Second, the effective receptive field is critical to operator performance. The optimal tradeoff between resolution and kernel size depends on the data. Relative operator performance varies with data sparsity, with some methods outperforming others in sparse scenarios.

Third, projection-based and hybrid methods occupy niche roles. Projection-based methods provide real-time performance, while hybrid methods achieve strong results in certain cases. However, neither consistently outperforms more fundamental operators.

Addressing the open question of which data representation performs best across point clouds from different sensor types, empirical results show that sparse convolution on cubic voxels achieves the highest average performance, highlighting its potential for future research in cross-sensor models. Results also emphasize the strong performance of kNN methods, suggesting the potential of hybrid representations.

\section{Conclusion and Future Work}
This work presented an experimental analysis of point cloud representations and learned operators for object detection across sensors.
Using a unified transformer-based meta architecture with emphasis on systematic comparison, we evaluated thirteen operator variants on real world Time-of-Flight, stereo LiDAR and 3+1D radar data.
The experiments show that the optimal choice of data representation and operator depends strongly on data density and distribution, with findings offering practical guidance for representation selection and forming a basis for future research on generalizable models that bridge the sensor domain gap.

Several directions remain for future work toward cross sensor generalization.
One open question is how to account for variations in auxiliary point cloud features, such as intensity and velocity, which differ by operating principle and hinder multi-sensor training.
Specialized mechanisms to optionally add or remove modalities may serve as a first step toward addressing this challenge. 
A further line of investigation is multi domain training, examining how additional data and architectural scaling impacts generalization.
Finally, our results suggest the potential for a dynamic operator that combines voxel and kNN strengths by adapting to local sparsity, which could serve as a unifying mechanism for robust performance across heterogeneous sensor domains.

\subsubsection{Acknowledgements}\mbox{}\par
This work was partially funded by the German Federal Ministry of Research, Technology and Space (BMFTR) under the grant Safe3D (12FH568KX2) and by Pepperl+Fuchs SE.

\bibliographystyle{splncs04}
\bibliography{sources}

\clearpage
\setcounter{page}{1}
\title{Revisiting Point Cloud Representations Across Heterogeneous Sensors}
\author{Supplementary Material}
\authorrunning{L. Reichardt et al.}
\titlerunning{Revisiting Point Cloud Representations}
\institute{}
\maketitle
\appendix
\setcounter{page}{1}

\section{Detailed Experimental Settings}
\label{sec:supp_imp_detail}

This supplementary section extends Section \ref{experiments:main-section}.

\subsection{Training Settings}

\subsubsection{Stereo and Time-of-Flight.}
Experiments on SUN RGB-D \cite{sunrgbd} used the training pipeline of GroupFree3D \cite{groupfree3d}.
Models were trained with the Adam optimizer \cite{adam} for 600 epochs and a batch size of 64, validating every 50 epochs.
The base learning rate was 0.001, the detection heads used 0.00005, with a step scheduler decaying to 0.1 learning rate at epochs 420, 480, and 540.
Gradient clipping was set to a maximum norm of 0.1, L2 weight decay was 1e-7, and dropout 0.1.
Loss weights were: objectness 0.4, bounding box regression 1.0, and semantic classification 0.1. Center, size, and heading losses used smooth L1 with deltas 0.1111, 0.0625, and 0.04, respectively. Size prediction was computed as the difference to a class-agnostic mean.

\subsubsection{LiDAR and Radar}

Training settings follow PointRCNN \cite{pointrcnn} and RadarPillars \cite{radarpillars}.
Models were trained for 80 epochs with a batch size of 8.
Optimization used Adam \cite{adam} and a OneCycle schedule with a 40\% warmup period to the maximum learning rate of 0.008
Gradient norms were clipped at 1.0, with weight decay at 0.01.
The point-wise head used a weighted smooth L1 loss for regression and binary cross-entropy for classification, with loss weights of 1.0 for both point classification and point box regression frin a class-wise mean.
For KITTI, the point cloud range was limited to $[0, -40, -3, 70.4, 40, 1]$ along the x, y, and z axes. For View-of-Delft, we used the single-frame data, limiting the point cloud range to $[0, -25.6, -3, 51.2, 25.6, 2]$.

\subsection{Meta-Architecture Settings}

All layers use batch normalization \cite{batchnorm} with a momentum of 0.1 and $\epsilon=0.001$, which improves numerical stability for spconv-based sparse 3D convolution \cite{second-spconv}.
The tokenizer applies ReLU activations, while the transformer uses GeLU \cite{gelu} following GroupFree3D \cite{groupfree3d}.
Position encoding is implemented as a two-layer, bias-free MLP with a ReLU activation between layers.
Transformer layers have 8 attention heads and a feed-forward network expansion factor of 4.
Data augmentation included random flipping, scaling, and rotation.

\subsubsection{Point-based Experiments}

PointNet++ \cite{pointnet++} and Edge Convolution \cite{dgcnnh} are implemented using OpenPoints \cite{pointnext}, while KPConv \cite{kpconv} uses Easy-KPConv \cite{easykpconv}. PointNet++ collapsed during training on View-of-Delft due to its sensitivity to sparsity, requiring a three times larger kernel size to produce stable results.

\vspace*{1\baselineskip}
\noindent
\begin{minipage}{0.48\textwidth}
\centering
\resizebox{0.9325\columnwidth}{!}{
\begin{tabular}{cccc}
\hline
\multicolumn{3}{l|}{\textbf{Representation}}                                                             & Pointcloud                                                                            \\
\multicolumn{3}{l|}{\textbf{Operator}}                                                                   & \begin{tabular}[c]{@{}c@{}}PointNet++\\ (geometric kNN)\end{tabular}                  \\
\multicolumn{3}{l|}{\textbf{Kernel size}}                                                                & -                                                                                     \\
\multicolumn{3}{l|}{\textbf{Channels}}                                                                   & (64,128,256,512)                                                                      \\
\multicolumn{3}{l|}{\textbf{Neighbors $k$}}                                                              & 15                                                                                    \\ \hline
\multicolumn{1}{l}{}                    & \multicolumn{1}{l}{}                & \textbf{$T$}             &                                                                          \\ \hline
\multirow{4}{*}{\textbf{SUN RGB-D}}     & \multicolumn{1}{c|}{\textit{T=64}}  & \multicolumn{1}{c|}{64}  & \multirow{11}{*}{\begin{tabular}[c]{@{}c@{}}n.a.\end{tabular}} \\
                                        & \multicolumn{1}{c|}{\textit{T=128}} & \multicolumn{1}{c|}{128} &                                                                                       \\
                                        & \multicolumn{1}{c|}{\textit{T=256}} & \multicolumn{1}{c|}{256} &                                                                                       \\
                                        & \multicolumn{1}{c|}{\textit{T=512}} & \multicolumn{1}{c|}{512} &                                                                                       \\
\multirow{4}{*}{\textbf{KITTI}}         & \multicolumn{1}{c|}{\textit{T=64}}  & \multicolumn{1}{c|}{64}  &                                                                                       \\
                                        & \multicolumn{1}{c|}{\textit{T=128}} & \multicolumn{1}{c|}{128} &                                                                                       \\
                                        & \multicolumn{1}{c|}{\textit{T=256}} & \multicolumn{1}{c|}{256} &                                                                                       \\
                                        & \multicolumn{1}{c|}{\textit{T=512}} & \multicolumn{1}{c|}{512} &                                                                                       \\
\multirow{3}{*}{\textbf{View-of-Delft}} & \multicolumn{1}{c|}{\textit{T=64}}  & \multicolumn{1}{c|}{64}  &                                                                                       \\
                                        & \multicolumn{1}{c|}{\textit{T=128}} & \multicolumn{1}{c|}{128} &                                                                                       \\
                                        & \multicolumn{1}{c|}{\textit{T=256}} & \multicolumn{1}{c|}{256} &                                                                                       \\ \hline
\end{tabular}
}
\end{minipage}
\begin{minipage}{0.48\textwidth}
\centering
\resizebox{1.0\columnwidth}{!}{
\begin{tabular}{cccc}
\hline
\multicolumn{3}{l|}{\textbf{Representation}}                                                             & Pointcloud                                                                     \\
\multicolumn{3}{l|}{\textbf{Operator}}                                                                   & \begin{tabular}[c]{@{}c@{}}Edge Convolution\\ (feature space kNN)\end{tabular} \\
\multicolumn{3}{l|}{\textbf{Kernel size}}                                                                & -                                                                              \\
\multicolumn{3}{l|}{\textbf{Channels}}                                                                   & (96, 192, 384, 768)                                                            \\
\multicolumn{3}{l|}{\textbf{Neighbors $k$}}                                                            & 15                                                                             \\ \hline
\multicolumn{1}{l}{}                    & \multicolumn{1}{l}{}                & \textbf{$T$}             & \textbf{}                                                                      \\ \hline
\multirow{4}{*}{\textbf{SUN RGB-D}}     & \multicolumn{1}{c|}{\textit{T=64}}  & \multicolumn{1}{c|}{64}  & \multirow{11}{*}{n.a.}                                                         \\
                                        & \multicolumn{1}{c|}{\textit{T=128}} & \multicolumn{1}{c|}{128} &                                                                                \\
                                        & \multicolumn{1}{c|}{\textit{T=256}} & \multicolumn{1}{c|}{256} &                                                                                \\
                                        & \multicolumn{1}{c|}{\textit{T=512}} & \multicolumn{1}{c|}{512} &                                                                                \\
\multirow{4}{*}{\textbf{KITTI}}         & \multicolumn{1}{c|}{\textit{T=64}}  & \multicolumn{1}{c|}{64}  &                                                                                \\
                                        & \multicolumn{1}{c|}{\textit{T=128}} & \multicolumn{1}{c|}{128} &                                                                                \\
                                        & \multicolumn{1}{c|}{\textit{T=256}} & \multicolumn{1}{c|}{256} &                                                                                \\
                                        & \multicolumn{1}{c|}{\textit{T=512}} & \multicolumn{1}{c|}{512} &                                                                                \\
\multirow{3}{*}{\textbf{View-of-Delft}} & \multicolumn{1}{c|}{\textit{T=64}}  & \multicolumn{1}{c|}{64}  &                                                                                \\
                                        & \multicolumn{1}{c|}{\textit{T=128}} & \multicolumn{1}{c|}{128} &                                                                                \\
                                        & \multicolumn{1}{c|}{\textit{T=256}} & \multicolumn{1}{c|}{256} &                                                                                \\ \hline
\end{tabular}
}
\end{minipage}

\noindent
\begin{minipage}{0.48\textwidth}
\centering
\resizebox{0.95\columnwidth}{!}{
\begin{tabular}{cccc}
\hline
\multicolumn{3}{l|}{\textbf{Representation}}                                                                                                                   & Pointcloud                                                          \\
\multicolumn{3}{l|}{\textbf{Operator}}                                                                                                                         & \begin{tabular}[c]{@{}c@{}}PointNet++\\ (fixed-radius)\end{tabular} \\
\multicolumn{3}{l|}{\textbf{Kernel size}}                                                                                                                      & -                                                                   \\
\multicolumn{3}{l|}{\textbf{Channels}}                                                                                                                         & (64,128,256,512)                                                    \\
\multicolumn{3}{l|}{\textbf{Max. points $n$}}                                                                                                                  & 15                                                                  \\ \hline
\multicolumn{1}{l}{}                                                                          & \multicolumn{1}{l}{}                & \textbf{$T$}             & \textbf{Radii /m}                                                   \\ \hline
\multirow{4}{*}{\textbf{SUN RGB-D}}                                                           & \multicolumn{1}{c|}{\textit{T=64}}  & \multicolumn{1}{c|}{64}  & (0.054, 0.108, 0.216, 0.432)                                        \\
                                                                                              & \multicolumn{1}{c|}{\textit{T=128}} & \multicolumn{1}{c|}{128} & (0.0375, 0.075, 0.15, 0.3)                                          \\
                                                                                              & \multicolumn{1}{c|}{\textit{T=256}} & \multicolumn{1}{c|}{256} & (0.0255, 0.051, 0.102, 0.204)                                       \\
                                                                                              & \multicolumn{1}{c|}{\textit{T=512}} & \multicolumn{1}{c|}{512} & (0.0172, 0.0345, 0.069, 0.138)                                      \\
\multirow{4}{*}{\textbf{KITTI}}                                                               & \multicolumn{1}{c|}{\textit{T=64}}  & \multicolumn{1}{c|}{64}  & (0.5746, 1.1493, 2.2986, 4.5972)                                    \\
                                                                                              & \multicolumn{1}{c|}{\textit{T=128}} & \multicolumn{1}{c|}{128} & (0.3673, 0.7347, 1.4694, 2.9388)                                    \\
                                                                                              & \multicolumn{1}{c|}{\textit{T=256}} & \multicolumn{1}{c|}{256} & (0.2604, 0.5208, 1.0416, 2.0832)                                    \\
                                                                                              & \multicolumn{1}{c|}{\textit{T=512}} & \multicolumn{1}{c|}{512} & (0.1644, 0.3288, 0.6576, 1.3152)                                    \\
\multirow{3}{*}{\textbf{\begin{tabular}[c]{@{}c@{}}View-of-Delft\\ \\ 3x Radii\end{tabular}}} & \multicolumn{1}{c|}{\textit{T=64}}  & \multicolumn{1}{c|}{64}  & (1.1893, 2.3787, 4.7574, 9.5148)                                    \\
                                                                                              & \multicolumn{1}{c|}{\textit{T=128}} & \multicolumn{1}{c|}{128} & (0.5152, 1.0305, 2.061, 4.122)                                      \\
                                                                                              & \multicolumn{1}{c|}{\textit{T=256}} & \multicolumn{1}{c|}{256} & (0.225, 0.45, 0.9, 1.8)                                             \\ \hline
\end{tabular}
}
\end{minipage}
\begin{minipage}{0.48\textwidth}
\centering
\resizebox{1.0\columnwidth}{!}{
\begin{tabular}{cccc}
\hline
\multicolumn{3}{l|}{\textbf{Representation}}                                                             & Pointcloud                                                                     \\
\multicolumn{3}{l|}{\textbf{Operator}}                                                                   & \begin{tabular}[c]{@{}c@{}}Kernel Point Convolution \end{tabular} \\
\multicolumn{3}{l|}{\textbf{Kernel size}}                                                                & 27                                                                             \\
\multicolumn{3}{l|}{\textbf{Channels}}                                                                   & (40, 80, 160, 320)                                                             \\
\multicolumn{3}{l|}{\textbf{Max. points $n$}}                                                            & 15                                                                             \\ \hline
\multicolumn{1}{l}{}                    & \multicolumn{1}{l}{}                & \textbf{$T$}             & \textbf{Radii /m}                                                              \\ \hline
\multirow{4}{*}{\textbf{SUN RGB-D}}     & \multicolumn{1}{c|}{\textit{T=64}}  & \multicolumn{1}{c|}{64}  & (0.054, 0.108, 0.216, 0.432)                                                   \\
                                        & \multicolumn{1}{c|}{\textit{T=128}} & \multicolumn{1}{c|}{128} & (0.0375, 0.075, 0.15, 0.3)                                                     \\
                                        & \multicolumn{1}{c|}{\textit{T=256}} & \multicolumn{1}{c|}{256} & (0.0255, 0.051, 0.102, 0.204)                                                  \\
                                        & \multicolumn{1}{c|}{\textit{T=512}} & \multicolumn{1}{c|}{512} & (0.0172, 0.0345, 0.069, 0.138)                                                 \\
\multirow{4}{*}{\textbf{KITTI}}         & \multicolumn{1}{c|}{\textit{T=64}}  & \multicolumn{1}{c|}{64}  & (0.5746, 1.1493, 2.2986, 4.5972)                                               \\
                                        & \multicolumn{1}{c|}{\textit{T=128}} & \multicolumn{1}{c|}{128} & (0.3673, 0.7347, 1.4694, 2.9388)                                               \\
                                        & \multicolumn{1}{c|}{\textit{T=256}} & \multicolumn{1}{c|}{256} & (0.2604, 0.5208, 1.0416, 2.0832)                                               \\
                                        & \multicolumn{1}{c|}{\textit{T=512}} & \multicolumn{1}{c|}{512} & (0.1644, 0.3288, 0.6576, 1.3152)                                               \\
\multirow{3}{*}{\textbf{View-of-Delft}} & \multicolumn{1}{c|}{\textit{T=64}}  & \multicolumn{1}{c|}{64}  & (1.1893, 2.3787, 4.7574, 9.5148)                                               \\
                                        & \multicolumn{1}{c|}{\textit{T=128}} & \multicolumn{1}{c|}{128} & (0.5152, 1.0305, 2.061, 4.122)                                                 \\
                                        & \multicolumn{1}{c|}{\textit{T=256}} & \multicolumn{1}{c|}{256} & (0.075, 0.15, 0.3, 0.6)                                                        \\ \hline
\end{tabular}
}
\end{minipage}

\vspace*{10\baselineskip}
\pagebreak
\subsubsection{Volumetric (Voxel) based Experiments}

Sparse 3D convolution \cite{SparseConvNet} is implemented with spconv \cite{second-spconv}. Octree convolution is implemented using O-CNN \cite{ocnn}.
Octrees produce partitions of size $8^n$ due to their octant structure, so for $T=128$ and $T=256$ the resulting tokens are subsampled with farthest point sampling as described in Section \ref{method:tokenizationandtransformer}.

\vspace*{1\baselineskip}
\noindent
\begin{minipage}{0.48\textwidth}
\centering
\resizebox{0.965\columnwidth}{!}{
\begin{tabular}{cccc}
\hline
\multicolumn{3}{l|}{\textbf{Representation}}                                                                     & Cartesian Cubic Voxels           \\
\multicolumn{3}{l|}{\textbf{Operator}}                                                                           & Sparse 3D Convolution           \\
\multicolumn{3}{l|}{\textbf{Kernel size}}                                                                        & (3x3x3)                         \\
\multicolumn{3}{l|}{\textbf{Channels}}                                                                           & (30,60,120,240)                 \\
\multicolumn{3}{l|}{\textbf{Max. points $n$}}                                                                    & 15 (initial layer)              \\ \hline
\multicolumn{1}{l}{}                    & \multicolumn{1}{l}{}                & \textbf{$T$} & \textbf{\begin{tabular}[c]{@{}c@{}}Voxel Size\\ (x,y,z) \textbackslash{}m\end{tabular}} \\ \hline
\multirow{4}{*}{\textbf{SUN RGB-D}}     & \multicolumn{1}{c|}{\textit{T=64}}  & \multicolumn{1}{c|}{63.97}       & 0.0360                          \\
                                        & \multicolumn{1}{c|}{\textit{T=128}} & \multicolumn{1}{c|}{127.93}      & 0.0250                          \\
                                        & \multicolumn{1}{c|}{\textit{T=256}} & \multicolumn{1}{c|}{257.93}      & 0.0170                          \\
                                        & \multicolumn{1}{c|}{\textit{T=512}} & \multicolumn{1}{c|}{512.04}      & 0.0115                          \\
\multirow{4}{*}{\textbf{KITTI}}         & \multicolumn{1}{c|}{\textit{T=64}}  & \multicolumn{1}{c|}{64.01}       & 0.3831                          \\
                                        & \multicolumn{1}{c|}{\textit{T=128}} & \multicolumn{1}{c|}{128.10}      & 0.2449                          \\
                                        & \multicolumn{1}{c|}{\textit{T=256}} & \multicolumn{1}{c|}{259.39}      & 0.1736                          \\
                                        & \multicolumn{1}{c|}{\textit{T=512}} & \multicolumn{1}{c|}{512.50}      & 0.1096                          \\
\multirow{3}{*}{\textbf{View-of-Delft}} & \multicolumn{1}{c|}{\textit{T=64}}  & \multicolumn{1}{c|}{63.99}       & 0.2643                          \\
                                        & \multicolumn{1}{c|}{\textit{T=128}} & \multicolumn{1}{c|}{127.88}      & 0.1145                          \\
                                        & \multicolumn{1}{c|}{\textit{T=256}} & \multicolumn{1}{c|}{181.63}      & 0.050                           \\ \hline
\end{tabular}
}
\end{minipage}
\begin{minipage}{0.48\textwidth}
\centering
\resizebox{1.0\columnwidth}{!}{
\begin{tabular}{cccc}
\hline
\multicolumn{3}{l|}{\textbf{Representation}}                                                                 & Spherical Voxels                                                                                                                        \\
\multicolumn{3}{l|}{\textbf{Operator}}                                                                       & Sparse 3D Convolution                                                                                                                   \\
\multicolumn{3}{l|}{\textbf{Kernel size}}                                                                    & (3x3x3)                                                                                                                                 \\
\multicolumn{3}{l|}{\textbf{Channels}}                                                                       & (30,60,120,240)                                                                                                                         \\
\multicolumn{3}{l|}{\textbf{Max. points $n$}}                                                                & 15 (initial layer)                                                                                                                      \\ \hline
\multicolumn{1}{l}{}                    & \multicolumn{1}{l}{}                & \textbf{$T$}                 & \textbf{\begin{tabular}[c]{@{}c@{}}Voxel Size\\ (r \textbackslash{}m, $\theta$ \textbackslash{}rad, $\phi$ \textbackslash{}rad)\end{tabular}} \\ \hline
\multirow{4}{*}{\textbf{SUN RGB-D}}     & \multicolumn{1}{c|}{\textit{T=64}}  & \multicolumn{1}{c|}{62.13}   & (0.1345, 0.0098, 0.0089)                                                                                                                \\
                                        & \multicolumn{1}{c|}{\textit{T=128}} & \multicolumn{1}{c|}{122.65}  & (0.0117, 0.0194, 0.0110)                                                                                                                \\
                                        & \multicolumn{1}{c|}{\textit{T=256}} & \multicolumn{1}{c|}{260.54}  & (0.0102, 0.0096, 0.0073)                                                                                                                \\
                                        & \multicolumn{1}{c|}{\textit{T=512}} & \multicolumn{1}{c|}{326.86} & (0.0299, 0.0044, 0.0045)                                                                                                                \\
\multirow{4}{*}{\textbf{KITTI}}         & \multicolumn{1}{c|}{\textit{T=64}}  & \multicolumn{1}{c|}{62.95}   & (0.3669, 0.0239, 0.0241)                                                                                                                \\
                                        & \multicolumn{1}{c|}{\textit{T=128}} & \multicolumn{1}{c|}{126.28}  & (0.0949, 0.0284, 0.0282)                                                                                                                \\
                                        & \multicolumn{1}{c|}{\textit{T=256}} & \multicolumn{1}{c|}{252.08}  & (0.0846, 0.0121, 0.0135)                                                                                                                \\
                                        & \multicolumn{1}{c|}{\textit{T=512}} & \multicolumn{1}{c|}{493.43}  & (0.0061, 0.0087, 0.0087)                                                                                                                \\
\multirow{3}{*}{\textbf{View-of-Delft}} & \multicolumn{1}{c|}{\textit{T=64}}  & \multicolumn{1}{c|}{63.94}   & (0.2189, 0.0156, 0.0158)                                                                                                                \\
                                        & \multicolumn{1}{c|}{\textit{T=128}} & \multicolumn{1}{c|}{126.65}  & (0.0695, 0.0123, 0.0124)                                                                                                                \\
                                        & \multicolumn{1}{c|}{\textit{T=256}} & \multicolumn{1}{c|}{197.90}  & (0.0513, 0.002, 0.002)                                                                                                                  \\                                                                 \hline
\end{tabular}
}
\end{minipage}

\noindent
\begin{minipage}{0.48\textwidth}
\centering
\resizebox{1.0\columnwidth}{!}{
\begin{tabular}{cccc}
\hline
\multicolumn{3}{l|}{\textbf{Representation}}                                                                & Cylindrial Voxels                                                                                                                   \\
\multicolumn{3}{l|}{\textbf{Operator}}                                                                      & Sparse 3D Convolution                                                                                                               \\
\multicolumn{3}{l|}{\textbf{Kernel size}}                                                                   & (3x3x3)                                                                                                                             \\
\multicolumn{3}{l|}{\textbf{Channels}}                                                                      & (30,60,120,240)                                                                                                                     \\
\multicolumn{3}{l|}{\textbf{Max. points $n$}}                                                               & 15 (initial layer)                                                                                                                  \\ \hline
\multicolumn{1}{l}{}                    & \multicolumn{1}{l}{}                & \textbf{$T$}                & \textbf{\begin{tabular}[c]{@{}c@{}}Voxel Size\\ (r \textbackslash{}m, theta \textbackslash{}rad, z \textbackslash{}m)\end{tabular}} \\ \hline
\multirow{4}{*}{\textbf{SUN RGB-D}}     & \multicolumn{1}{c|}{\textit{T=64}}  & \multicolumn{1}{c|}{62.52}  & (0.1540, 0.0125, 0.0130)                                                                                                            \\
                                        & \multicolumn{1}{c|}{\textit{T=128}} & \multicolumn{1}{c|}{126.31} & (0.0494, 0.0103, 0.0124)                                                                                                            \\
                                        & \multicolumn{1}{c|}{\textit{T=256}} & \multicolumn{1}{c|}{248.36} & (0.0773, 0.0055, 0.0071)                                                                                                            \\
                                        & \multicolumn{1}{c|}{\textit{T=512}} & \multicolumn{1}{c|}{510.29} & (0.0269, 0.0048, 0.0054)                                                                                                            \\
\multirow{4}{*}{\textbf{KITTI}}         & \multicolumn{1}{c|}{\textit{T=64}}  & \multicolumn{1}{c|}{63.13}  & (0.2111, 0.0664, 0.0674)                                                                                                            \\
                                        & \multicolumn{1}{c|}{\textit{T=128}} & \multicolumn{1}{c|}{125.23} & (0.2717, 0.0477, 0.0440)                                                                                                            \\
                                        & \multicolumn{1}{c|}{\textit{T=256}} & \multicolumn{1}{c|}{251.68} & (0.0890, 0.0560, 0.0544)                                                                                                            \\
                                        & \multicolumn{1}{c|}{\textit{T=512}} & \multicolumn{1}{c|}{503.09} & (0.0554, 0.0351, 0.0361)                                                                                                            \\
\multirow{3}{*}{\textbf{View-of-Delft}} & \multicolumn{1}{c|}{\textit{T=64}}  & \multicolumn{1}{c|}{65.35}  & (0.2434, 0.0615, 0.0613)                                                                                                            \\
                                        & \multicolumn{1}{c|}{\textit{T=128}} & \multicolumn{1}{c|}{128.68} & (0.2539, 0.0229, 0.0227)                                                                                                            \\
                                        & \multicolumn{1}{c|}{\textit{T=256}} & \multicolumn{1}{c|}{177.56} & (0,0566, 0.0188, 0.0188)                                                                                                            \\ \hline
\end{tabular}
}
\end{minipage}
\begin{minipage}{0.48\textwidth}
\centering
\resizebox{0.92\columnwidth}{!}{
\begin{tabular}{cccc}
\hline
\multicolumn{3}{l|}{\textbf{Representation}}                                                             & Cartesian Octree      \\
\multicolumn{3}{l|}{\textbf{Operator}}                                                                   & Sparse 3D Convolution \\
\multicolumn{3}{l|}{\textbf{Kernel size}}                                                                & (3x3x3)               \\
\multicolumn{3}{l|}{\textbf{Channels}}                                                                   & (30,60,120,240)       \\
\multicolumn{3}{l|}{\textbf{Max. points $n$}}                                                            & n.a.    \\ \hline
\multicolumn{1}{l}{}                    & \multicolumn{1}{l}{}                & \textbf{$T$}             & \textbf{Tree Depth}   \\ \hline
\multirow{4}{*}{\textbf{SUN RGB-D}}     & \multicolumn{1}{c|}{\textit{T=64}}  & \multicolumn{1}{c|}{64}  & 2                     \\
                                        & \multicolumn{1}{c|}{\textit{T=128}} & \multicolumn{1}{c|}{512} & 3                     \\
                                        & \multicolumn{1}{c|}{\textit{T=256}} & \multicolumn{1}{c|}{512} & 3                     \\
                                        & \multicolumn{1}{c|}{\textit{T=512}} & \multicolumn{1}{c|}{512} & 3                     \\
\multirow{4}{*}{\textbf{KITTI}}         & \multicolumn{1}{c|}{\textit{T=64}}  & \multicolumn{1}{c|}{64}  & 2                     \\
                                        & \multicolumn{1}{c|}{\textit{T=128}} & \multicolumn{1}{c|}{512} & 3                     \\
                                        & \multicolumn{1}{c|}{\textit{T=256}} & \multicolumn{1}{c|}{512} & 3                     \\
                                        & \multicolumn{1}{c|}{\textit{T=512}} & \multicolumn{1}{c|}{512} & 3                     \\
\multirow{3}{*}{\textbf{View-of-Delft}} & \multicolumn{1}{c|}{\textit{T=64}}  & \multicolumn{1}{c|}{64}  & 2                     \\
                                        & \multicolumn{1}{c|}{\textit{T=128}} & \multicolumn{1}{c|}{512} & 3                     \\
                                        & \multicolumn{1}{c|}{\textit{T=256}} & \multicolumn{1}{c|}{512} & 3                     \\ \hline
\end{tabular}
}
\end{minipage}
\subsubsection{Projection-based Experiments}

Projection based methods are implemented in PyTorch \cite{pytorch}.

\vspace*{1\baselineskip}
\noindent
\begin{minipage}{0.48\textwidth}
\centering
\resizebox{1.0\columnwidth}{!}{
\begin{tabular}{cccc}
\hline
\multicolumn{3}{l|}{\textbf{Representation}}                                                                & Polar BEV                                                 \\
\multicolumn{3}{l|}{\textbf{Operator}}                                                                      & 2D Convolution                                            \\
\multicolumn{3}{l|}{\textbf{Kernel size}}                                                                   & 3x3                                                       \\
\multicolumn{3}{l|}{\textbf{Channels}}                                                                      & (50, 100, 200, 400)                                       \\
\multicolumn{3}{l|}{\textbf{Max. points $n$}}                                                               & 15                                                        \\ \hline
\multicolumn{1}{l}{}                    & \multicolumn{1}{l}{}                & \textbf{$T$}                & \textbf{\begin{tabular}[c]{@{}c@{}}Pillar Size\\ (r \textbackslash{}m, theta \textbackslash{}rad)\end{tabular}} \\ \hline
\multirow{4}{*}{\textbf{SUN RGB-D}}     & \multicolumn{1}{c|}{\textit{T=64}}  & \multicolumn{1}{c|}{64.46}  & (0.0269, 0.0072)                                          \\
                                        & \multicolumn{1}{c|}{\textit{T=128}} & \multicolumn{1}{c|}{159.54} & (0.0122, 0.0051)                                          \\
                                        & \multicolumn{1}{c|}{\textit{T=256}} & \multicolumn{1}{c|}{212.70} & (0.0101, 0.004)                                           \\
                                        & \multicolumn{1}{c|}{\textit{T=512}} & \multicolumn{1}{c|}{349.58} & (0.0112, 0.0021)                                          \\
\multirow{4}{*}{\textbf{KITTI}}         & \multicolumn{1}{c|}{\textit{T=64}}  & \multicolumn{1}{c|}{63.22}  & (0.3122, 0.014)                                           \\
                                        & \multicolumn{1}{c|}{\textit{T=128}} & \multicolumn{1}{c|}{125.54} & (0.0589, 0.0434)                                          \\
                                        & \multicolumn{1}{c|}{\textit{T=256}} & \multicolumn{1}{c|}{251.58} & (0.0465, 0.0233)                                          \\
                                        & \multicolumn{1}{c|}{\textit{T=512}} & \multicolumn{1}{c|}{498.30} & (0.0401, 0.0101)                                          \\
\multirow{3}{*}{\textbf{View-of-Delft}} & \multicolumn{1}{c|}{\textit{T=64}}  & \multicolumn{1}{c|}{65.83}  & (0.1018, 0.0185)                                          \\
                                        & \multicolumn{1}{c|}{\textit{T=128}} & \multicolumn{1}{c|}{133.98} & (0.0227, 0.020)                                           \\
                                        & \multicolumn{1}{c|}{\textit{T=256}} & \multicolumn{1}{c|}{176.74} & (0.010, 0.008)                                            \\\hline
\end{tabular}
}
\end{minipage}
\begin{minipage}{0.48\textwidth}
\centering
\resizebox{0.955\columnwidth}{!}{
\begin{tabular}{cccc}
\hline
\multicolumn{3}{l|}{\textbf{Representation}}                                                                & Cartesian BEV                     \\
\multicolumn{3}{l|}{\textbf{Operator}}                                                                      & 2D Convolution                    \\
\multicolumn{3}{l|}{\textbf{Kernel size}}                                                                   & 3x3                               \\
\multicolumn{3}{l|}{\textbf{Channels}}                                                                      & (50, 100, 200, 400)               \\
\multicolumn{3}{l|}{\textbf{Max. points $n$}}                                                               & 15                                \\ \hline
\multicolumn{1}{l}{}                    & \multicolumn{1}{l}{}                & \textbf{$T$}                & \textbf{\begin{tabular}[c]{@{}c@{}}Pillar Size\\ (x,y) \textbackslash{}m\end{tabular}} \\ \hline
\multirow{4}{*}{\textbf{SUN RGB-D}}     & \multicolumn{1}{c|}{\textit{T=64}}  & \multicolumn{1}{c|}{63.99}  & 0.0226                            \\
                                        & \multicolumn{1}{c|}{\textit{T=128}} & \multicolumn{1}{c|}{127.88} & 0.0146                            \\
                                        & \multicolumn{1}{c|}{\textit{T=256}} & \multicolumn{1}{c|}{234.95} & 0.0100                            \\
                                        & \multicolumn{1}{c|}{\textit{T=512}} & \multicolumn{1}{c|}{511.92} & 0.0061                            \\
\multirow{4}{*}{\textbf{KITTI}}         & \multicolumn{1}{c|}{\textit{T=64}}  & \multicolumn{1}{c|}{64.02}  & 0.3822                            \\
                                        & \multicolumn{1}{c|}{\textit{T=128}} & \multicolumn{1}{c|}{117.32} & 0.2549                            \\
                                        & \multicolumn{1}{c|}{\textit{T=256}} & \multicolumn{1}{c|}{256.06} & 0.1496                            \\
                                        & \multicolumn{1}{c|}{\textit{T=512}} & \multicolumn{1}{c|}{511.6}  & 0.0896                            \\
\multirow{3}{*}{\textbf{View-of-Delft}} & \multicolumn{1}{c|}{\textit{T=64}}  & \multicolumn{1}{c|}{64.06}  & 0.1692                            \\
                                        & \multicolumn{1}{c|}{\textit{T=128}} & \multicolumn{1}{c|}{127.90} & 0.0598                            \\
                                        & \multicolumn{1}{c|}{\textit{T=256}} & \multicolumn{1}{c|}{201.78} & 0.101                             \\ \hline
\end{tabular}
}
\end{minipage}

\noindent
\begin{minipage}{0.48\textwidth}
\centering
\resizebox{1.0\columnwidth}{!}{
\begin{tabular}{cccc}
\hline
\multicolumn{3}{l|}{\textbf{Representation}}                                                             & Depth / Range Image        \\
\multicolumn{3}{l|}{\textbf{Operator}}                                                                   & 2D Convolution             \\
\multicolumn{3}{l|}{\textbf{Kernel size}}                                                                & 3x3                        \\
\multicolumn{3}{l|}{\textbf{Channels}}                                                                   & (50, 100, 200, 400)        \\
\multicolumn{3}{l|}{\textbf{Max. points $n$}}                                                            & n.a.                       \\ \hline
\multicolumn{1}{l}{}                    & \multicolumn{1}{l}{}                & \textbf{$T$}             & \textbf{Height, Width /px} \\ \hline
\multirow{4}{*}{\textbf{SUN RGB-D}}     & \multicolumn{1}{c|}{\textit{T=64}}  & \multicolumn{1}{c|}{64}  & (128, 128)                 \\
                                        & \multicolumn{1}{c|}{\textit{T=128}} & \multicolumn{1}{c|}{128} & (128, 256)                 \\
                                        & \multicolumn{1}{c|}{\textit{T=256}} & \multicolumn{1}{c|}{256} & (256, 256)                 \\
                                        & \multicolumn{1}{c|}{\textit{T=512}} & \multicolumn{1}{c|}{512} & (256, 512)                 \\
\multirow{4}{*}{\textbf{KITTI}}         & \multicolumn{1}{c|}{\textit{T=64}}  & \multicolumn{1}{c|}{64}  & (32, 512)                  \\
                                        & \multicolumn{1}{c|}{\textit{T=128}} & \multicolumn{1}{c|}{128} & (64, 512)                  \\
                                        & \multicolumn{1}{c|}{\textit{T=256}} & \multicolumn{1}{c|}{256} & (64, 1024)                 \\
                                        & \multicolumn{1}{c|}{\textit{T=512}} & \multicolumn{1}{c|}{512} & (64, 2048)                 \\
\multirow{3}{*}{\textbf{View-of-Delft}} & \multicolumn{1}{c|}{\textit{T=64}}  & \multicolumn{1}{c|}{65}  & (80, 208)                  \\
                                        & \multicolumn{1}{c|}{\textit{T=128}} & \multicolumn{1}{c|}{144} & (128, 288)                 \\
                                        & \multicolumn{1}{c|}{\textit{T=256}} & \multicolumn{1}{c|}{476} & (224, 544)                 \\ \hline
\end{tabular}
}
\end{minipage}
\begin{minipage}{0.48\textwidth}
\centering
\resizebox{1.0\columnwidth}{!}{
}
\end{minipage}

\subsubsection{Hybrid Experiments}

Hybrid methods are implemented in PyTorch \cite{pytorch} and with spconv \cite{second-spconv}, following the original implementations \cite{spvcnn-torchsparse,waffleiron}.

\vspace*{1\baselineskip}
\noindent
\begin{minipage}{0.48\textwidth}
\centering
\resizebox{0.925\columnwidth}{!}{
\begin{tabular}{cccc}
\hline
\multicolumn{3}{l|}{\textbf{Representation}}                                                                & Hybrid                                                                   \\
\multicolumn{3}{l|}{\textbf{Operator}}                                                                      & \begin{tabular}[c]{@{}c@{}}Sparse Point-Voxel\\ Convolution\end{tabular} \\
\multicolumn{3}{l|}{\textbf{Kernel size}}                                                                   & 3x3x3 (voxel branch)                                                     \\
\multicolumn{3}{l|}{\textbf{Channels}}                                                                      & (28, 56, 112, 224)                                                       \\
\multicolumn{3}{l|}{\textbf{Max. points $n$}}                                                               & n.a.                                                                     \\ \hline
\multicolumn{1}{l}{}                    & \multicolumn{1}{l}{}                & \textbf{$T$}                & \textbf{(x, y, z) \textbackslash{}m}                                     \\ \hline
\multirow{4}{*}{\textbf{SUN RGB-D}}     & \multicolumn{1}{c|}{\textit{T=64}}  & \multicolumn{1}{c|}{63.97}  & 0.0360                                                                   \\
                                        & \multicolumn{1}{c|}{\textit{T=128}} & \multicolumn{1}{c|}{127.93} & 0.0250                                                                   \\
                                        & \multicolumn{1}{c|}{\textit{T=256}} & \multicolumn{1}{c|}{512.04} & 0.0115                                                                   \\
                                        & \multicolumn{1}{c|}{\textit{T=512}} & \multicolumn{1}{c|}{64.01}  & 0.3831                                                                   \\
\multirow{4}{*}{\textbf{KITTI}}         & \multicolumn{1}{c|}{\textit{T=64}}  & \multicolumn{1}{c|}{64.01}  & 0.3831                                                                   \\
                                        & \multicolumn{1}{c|}{\textit{T=128}} & \multicolumn{1}{c|}{128.10} & 0.2449                                                                   \\
                                        & \multicolumn{1}{c|}{\textit{T=256}} & \multicolumn{1}{c|}{259.39} & 0.1736                                                                   \\
                                        & \multicolumn{1}{c|}{\textit{T=512}} & \multicolumn{1}{c|}{512.50} & 0.1096                                                                   \\
\multirow{3}{*}{\textbf{View-of-Delft}} & \multicolumn{1}{c|}{\textit{T=64}}  & \multicolumn{1}{c|}{63.99}  & 0.2643                                                                   \\
                                        & \multicolumn{1}{c|}{\textit{T=128}} & \multicolumn{1}{c|}{127.88} & 0.1145                                                                   \\
                                        & \multicolumn{1}{c|}{\textit{T=256}} & \multicolumn{1}{c|}{181.63} & 0.0500                                                                   \\ \hline
\end{tabular}
}
\end{minipage}
\begin{minipage}{0.48\textwidth}
\centering
\resizebox{1.0\columnwidth}{!}{
\begin{tabular}{cccc}
\hline
\multicolumn{3}{l|}{\textbf{Representation}}                                                                & Hybrid                                                                      \\
\multicolumn{3}{l|}{\textbf{Operator}}                                                                      & \begin{tabular}[c]{@{}c@{}}Tri-Plane Convolution\\\end{tabular} \\
\multicolumn{3}{l|}{\textbf{Kernel size}}                                                                   & 3x3                                                                         \\
\multicolumn{3}{l|}{\textbf{Channels}}                                                                      & (26, 52, 104, 208)                                                          \\
\multicolumn{3}{l|}{\textbf{Max. points $n$}}                                                               & n.a.                                                                        \\ \hline
\multicolumn{1}{l}{}                    & \multicolumn{1}{l}{}                & \textbf{$T$}                & \textbf{(x, y, z) \textbackslash{}m}                                        \\ \hline
\multirow{4}{*}{\textbf{SUN RGB-D}}     & \multicolumn{1}{c|}{\textit{T=64}}  & \multicolumn{1}{c|}{63.97}  & 0.0360                                                                      \\
                                        & \multicolumn{1}{c|}{\textit{T=128}} & \multicolumn{1}{c|}{127.93} & 0.0250                                                                      \\
                                        & \multicolumn{1}{c|}{\textit{T=256}} & \multicolumn{1}{c|}{512.04} & 0.0115                                                                      \\
                                        & \multicolumn{1}{c|}{\textit{T=512}} & \multicolumn{1}{c|}{64.01}  & 0.3831                                                                      \\
\multirow{4}{*}{\textbf{KITTI}}         & \multicolumn{1}{c|}{\textit{T=64}}  & \multicolumn{1}{c|}{64.01}  & 0.3831                                                                      \\
                                        & \multicolumn{1}{c|}{\textit{T=128}} & \multicolumn{1}{c|}{128.10} & 0.2449                                                                      \\
                                        & \multicolumn{1}{c|}{\textit{T=256}} & \multicolumn{1}{c|}{259.39} & 0.1736                                                                      \\
                                        & \multicolumn{1}{c|}{\textit{T=512}} & \multicolumn{1}{c|}{512.50} & 0.1096                                                                      \\
\multirow{3}{*}{\textbf{View-of-Delft}} & \multicolumn{1}{c|}{\textit{T=64}}  & \multicolumn{1}{c|}{63.99}  & 0.2643                                                                      \\
                                        & \multicolumn{1}{c|}{\textit{T=128}} & \multicolumn{1}{c|}{127.88} & 0.1145                                                                      \\
                                        & \multicolumn{1}{c|}{\textit{T=256}} & \multicolumn{1}{c|}{181.63} & 0.0500                                                                      \\ \hline
\end{tabular}
}
\end{minipage}

\end{document}